\documentclass[iicol, pdflatex,sn-mathphys-num]{sn-jnl}

\usepackage{comment}
\usepackage{graphicx}
\usepackage{multirow}
\usepackage{amsmath,amssymb,amsfonts}
\usepackage{amsthm}
\usepackage{mathrsfs}
\usepackage[title]{appendix}
\usepackage{xcolor}
\usepackage{textcomp}
\usepackage{manyfoot}
\usepackage{booktabs}
\usepackage[utf8]{inputenc}
\usepackage{algorithm}
\usepackage{algorithmicx}
\usepackage{algpseudocode}
\usepackage{listings}
\theoremstyle{thmstyleone}
\newtheorem{theorem}{Theorem}
\newtheorem{proposition}[theorem]{Proposition}
\theoremstyle{thmstyletwo}

\theoremstyle{thmstylethree}

\begin{document}

\title[Beyond Payload]{
  Beyond Nominal Payload: Flow-Matching based Robotic Trajectory Generation with Payload Conditioning}

\author[1]{\fnm{Yusen}  \sur{Wan}}\email{yusenwan@uw.edu}
\author[1]{\fnm{Zeyuan} \sur{Chen}}\email{zeyuanc@uw.edu}
\author[1]{\fnm{Qianshi}\sur{Zou}}\email{zouqs2@uw.edu}
\author*[1]{\fnm{Xu}    \sur{Chen}}\email{chx@uw.edu}

\affil*[1]{%
  \orgdiv{Department of Mechanical Engineering},
  \orgname{University of Washington},
  \orgaddress{%
    \street{3900 E Stevens Way NE}, \city{Seattle},
    \postcode{98195}, \state{WA}, \country{United States}}}

\abstract{%
The dogma of robotic design and application is to select hardware based on the payload rating.
However, nominal payload ratings characterize static actuator limits but ignore the profound influence of trajectory geometry on dynamic torque demand. 
We analyze how trajectory geometric and dynamic properties such as the joint coordination patterns, velocity scheduling, and posture sequencing encoded in a joint-space trajectory collectively determine the distribution of torque demands across actuators and time, enabling or constraining capacity independently of hardware limits.
Building on the insight, we introduce FM-PCTG (Flow-Matching-based Payload-Conditioned Trajectory Generation), which uses conditional flow matching to learn a continuous transport map from a Gaussian prior to the payload-conditioned manifold of dynamically feasible joint-space trajectories, enabling single-shot generation of trajectories whose geometry is optimized for a specified payload.
Evaluated across three collaborative robot platforms (Franka Research~3, Universal Robots UR5e, RichTech DEX), FM-PCTG improves rated payload by 17.84\% over the best classical planner on the FR3 (from 5.47\,kg to 6.44\,kg) and achieves a
21.0\% improvement in mean executable payload on physical hardware, with 10.63ms mean inference latency versus 20.96ms for the best classical baseline.
These results establish that (i) payload capacity is not fixed by hardware but shaped by trajectory design, and that (ii) this relationship can be systematically learned and exploited to extend robot capabilities without hardware modification, with direct implications for industrial manipulation, construction robotics, and assistive systems operating near their physical limits.}


\maketitle

%% ============================================================
\section{Introduction}
\label{sec:introduction}
%% ============================================================

\begin{figure*}[t]
\centering
\includegraphics[width=\textwidth]{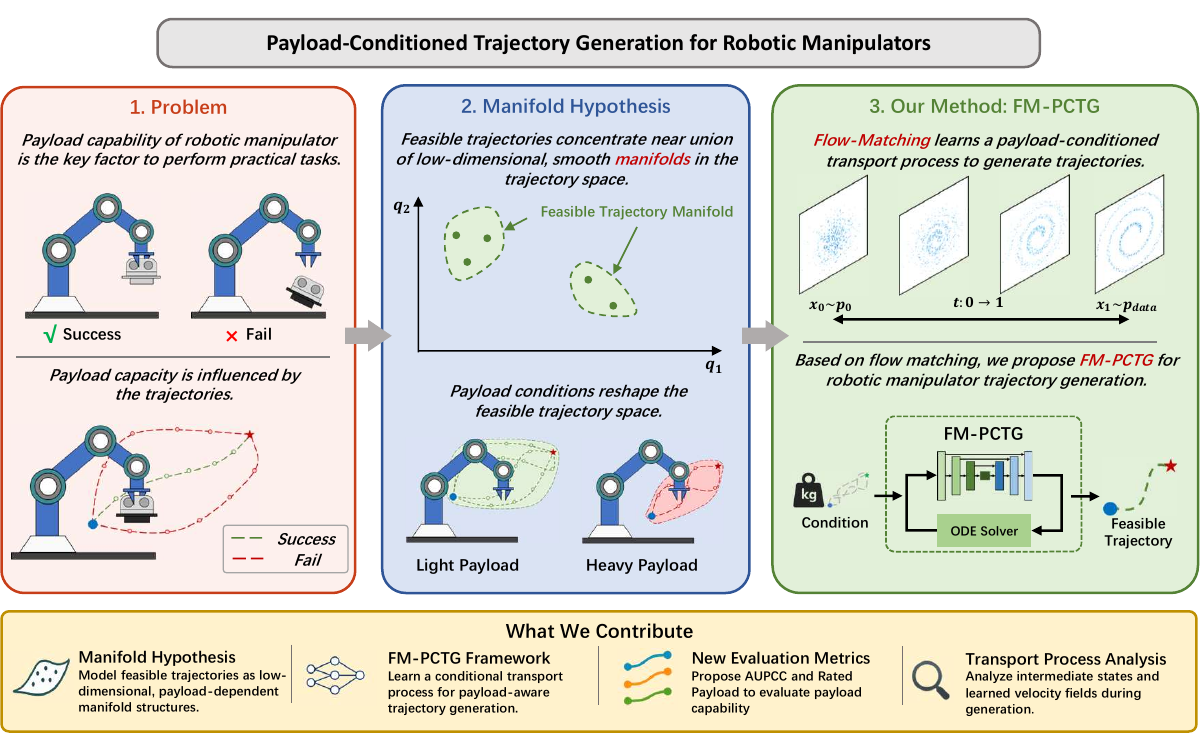}
\caption{%
\textbf{Overview of the focused problem and results.}
For the same start and goal, the choice of trajectory affects the payload a manipulator can carry within its joint torque limits.
We hypothesize that feasible trajectories concentrate near low-dimensional manifolds whose geometry varies with payload.
Guided by this hypothesis, FM-PCTG learns a flow that transforms Gaussian noise into a joint-space trajectory conditioned on the start, goal, and target payload.}
\label{fig:overview}
\end{figure*}

The convention of selecting a robotic manipulator has been based on its nominal payload---a perceived hardware constant fixed at manufacture, that bounds the mass the manipulator can carry.
However, human manipulation capacity is seldom characterized by a single number, but more understood in relation to the task being performed.
For a multi-degree-of-freedom robot executing a dynamic task, capacity is likewise a property of motion.
The trajectory the robot follows governs how torque demand is allocated across its actuators and over time; it is this allocation, not the payload mass in isolation, that determines when a joint reaches its limit.
More specifically, the torque at each joint satisfies the inverse dynamics equation
\begin{equation}
\label{eq:inverse_dynamics}
  \tau = M(q;\,l)\,\ddot{q} + C(q,\dot{q};\,l)\,\dot{q} + g(q;\,l),
\end{equation}
where $q$, $\dot{q}$, $\ddot{q}$ are the joint angle, velocity, and acceleration vectors; $l$ is the end-effector payload mass; and $M$, $C$, $g$ are the inertia, Coriolis/centrifugal, and gravity terms, all jointly dependent on configuration and payload.
Because Eq.~\ref{eq:inverse_dynamics} is determined by both $l$ and the trajectory shape $(q(t),\dot{q}(t),\ddot{q}(t))$, different trajectories connecting identical start and goal states produce fundamentally different torque profiles under the same payload (Figure \ref{fig:overview}: first column).
A trajectory passing through mechanically disadvantaged configurations, concentrating velocity peaks at high-inertia postures, or placing disproportionate demand on a single joint will saturate an actuator at a fraction of the payload that a geometrically favorable trajectory could support.
The resulting payload differences, based on our experimental data, can be up to $2.7\,\text{kg}$---54\% of the robot's nominal rating---between trajectory-generation methods on identical hardware and identical start--goal pairs.

Despite intuition and actual data, classic robotics have treated payload capacity as a hardware property rather than a trajectory design problem. 
On the other hand, sampling-based planners~\cite{PRM,RRT,RRTp} optimize geometric feasibility; optimization-based planners~\cite{cite14-CHOMP,cite15-STOMP,cite16-TrajOpt} minimize smoothness and obstacle-clearance costs; and control-based methods~\cite{mpc,teb} optimize short-horizon behavior.
These existing frameworks have treated actuator limits as pass/fail constraints, rather than as design objectives, producing a systematic underutilization of available actuator capacity.
Alternatively, learning-based methods offer a path forward by capturing the distributional structure of dynamically favorable rajectories~\cite{MPN,RPR,MPD,DP}.
The recent work of Pasricha et al.~\cite{ddim_for_traj}, for example, directly targets super-nominal payload generation using payload-conditioned diffusion, proving that payload-conditioned generative modeling can extend achievable capacity.

\emph{Stepping beyond existing work, this paper identifies why certain trajectory geometries support higher payloads, and how to generate them more efficiently.} 
Figure \ref{fig:overview} provides an overview of the problem formulation and main results.
Our main observation is that the set of dynamically feasible trajectories under a given payload does not distribute uniformly across the ambient trajectory space; instead, it concentrates near a low-dimensional, piecewise-smooth manifold---a union of branches corresponding to qualitatively distinct motion strategies (e.g.,\ elbow-up vs.\ elbow-down, different via-point sequences)~\cite{manifold1,manifold2}.
Payload-feasible trajectory generation is therefore a manifold-learning problem, and the choice of generative model matters: a model whose transport path approaches this manifold monotonically during inference has a fundamental structural advantage over one that does not (Figure \ref{fig:overview}: second column).
We demonstrate both formally and empirically that flow matching is better suited to this problem than diffusion from a geometric underpinning.
Under conditional flow matching~\cite{flow-matching1,flow-matching2}, the transported sample $X_t = (1-t)X_0 + tX_1$ is a convex combination of noise and a feasible trajectory; its distance to the feasible manifold decreases monotonically as $t \to 1$.
Under diffusion, reverse denoising must navigate from a fully corrupted---and
generically infeasible---starting point back to the feasible manifold, guided
only by an approximate score function trained on noise-convolved data.
This structural difference translates into measurable advantages in feasibility
rate, inference speed, and conditional diversity at high payload levels.

Based on this analysis, we propose a Flow-Matching-based Payload-Conditioned Trajectory Generation (FM-PCTG) for robotic manipulators.
FM-PCTG learns the distributional relationship between payload and trajectory geometry from a large-scale labeled dataset, and at inference time generates dynamically feasible joint-space trajectories conditioned on a specified payload, start state, and goal state, in a single ODE integration pass (Figure \ref{fig:overview}: third column).
Beyond generation, we use the learned velocity field as an analysis tool to identify which joints are the binding constraints at each payload level and to characterize the structural properties distinguishing high-payload from low-payload trajectories, providing physical interpretation of what the model has learned.
Along the way, we also form a systematic evaluation metrics for payload conditioning based on the area under the payload coverage curve (AUPCC), leading to a Rated Payload (RP) for practical applications.

\emph{Beyond a new way of elevating trajectory-generation performance, this work demonstrates that nominal payload alone cannot fully characterize the payload capacity of a manipulator in a specific dynamic task.} 
By treating trajectory geometry as a controllable degree of freedom, payload-conditioned trajectory generation can exploit the available torque margin and expand the feasible operating envelope of existing hardware without hardware modification. 
This is particularly relevant to intermittent high-payload manipulation, where task feasibility may be limited by a short-duration torque peak at a specific joint rather than by the overall actuator capacity of the manipulator. 
Such operation, however, must remain subject to joint torque limits, thermal loading, duty-cycle constraints, and sim-to-real uncertainty. Super-nominal payload operation should therefore be interpreted as a constrained operating mode enabled by trajectory design, rather than as a replacement for the nominal payload rating.

The main contributions of this paper are:
\begin{enumerate}
  \item \textbf{A new physical insight with formal support:} Payload-feasible trajectories concentrate near a low-dimensional manifold in trajectory space. 
  We repurpose the Flow-matching concept for robot trajectory generation, and prove that flow matching's linear-interpolant     transport approaches the payload-feasible manifold monotonically---a structural property diffusion-based methods lack.
  \item \textbf{FM-PCTG} provides a complete and first-of-its-kind pipeline for payload-conditioned trajectory generation using     conditional flow matching, with residual trajectory parameterization, smooth payload embedding, and feasibility-aware post-processing.
  \item \textbf{Physical interpretation:}    Using inverse dynamics on generated FR3 trajectories, we show how the limiting actuator and the distribution of joint torque margins vary with payload.
  \item \textbf{Validated experiments:} We compare FM-PCTG with classical planners and DDPM-PCTG in simulation and evaluate payload performance on UR5e and DEX hardware.
  \item \textbf{Systematic evaluation and practical application:} We introduce Area Under the Payload Coverage Curve (AUPCC) and Rated Payload (RP) to evaluate the overall and reliable payload capability of trajectory-generation methods.
  \item \textbf{Safety guidance:}  Characterization of thermal limits, duty-cycle constraints, and operational envelopes for deploying FM-PCTG at super-nominal payloads.
\end{enumerate}

The remainder of this paper is organized as follows. 
Section \ref{sec:foundations} introduces the physical foundations of trajectory geometry and payload capacity. 
Section \ref{sec:method} introduces the proposed FM-PCTG method for payload-conditioned trajectory generation.  
Section \ref{sec:experiments} introduces the simulation and real-world experiments and evaluates the proposed method. 
Section \ref{sec:physical_interpretation} analyzes the physical characteristics learned by the model. 
Section \ref{sec:safety} discusses the safety considerations and operational envelope for super-nominal payload operation. 
Section \ref{sec:discussion} concludes the paper and discusses the limitations and future work.

%% ============================================================
\section{Physical Foundations of Trajectory Geometry and Payload Capacity for Robot Planning}
\label{sec:foundations}
%% ============================================================

In this section, we frame feasible trajectories under a given payload as a low-dimensional, piecewise-smooth manifold in the ambient joint-space trajectory space. 
We show that this manifold structure is why conditional generative modeling outperforms instance-wise planning for this problem.

\subsection{The Payload-Feasible Manifold}
\label{subsec:manifold}

For a manipulator with $n$ joints, a trajectory $X = [x_0, \ldots, x_{K-1}]^\top \in \mathbb{R}^{K \times n}$ is \emph{payload-feasible at level $l$} if the joint torques from Eq.~\ref{eq:inverse_dynamics} satisfy $\|\tau_k\|_\infty \leq \tau_{\max}$ for all $k$.
The feasible set is
\begin{equation}
\label{eq:feasible_set}
  \mathcal{F}_l
  = \bigl\{X \in \mathbb{R}^{K \times n} :\
    \tau(X,l) \leq \tau_{\max}\bigr\},
\end{equation}
where the inequality is component-wise.

Although the trajectory in Eq. \ref{eq:feasible_set} is represented in a $K\times n$ dimensional space, the states in the trajectory are not independent, which actually influence the dimension of the feasible set $\mathcal{F}_l$.
In practice, $\mathcal{F}_l$ is further restricted by trajectory continuity, boundary conditions, joint limits, workspace, kinematics, and dynamics.
Therefore, the dense waypoint representation $X$ contains substantial redundancy, and the effective degrees of freedom of physically meaningful trajectories are much lower than the dimension of the original trajectory space. 
One can note the \emph{relative sparsity} of feasible trajectories: rather than being uniformly distributed in the ambient trajectory space, they concentrate near lower-dimensional, piecewise-smooth structures shaped by the physics of Eq.~\ref{eq:inverse_dynamics}. 
Following the manifold hypothesis, these structures can be viewed as a union of multiple branches corresponding to different motion patterns.

In addition, increasing the end effector payload mass $l$ scales the inertia and gravity terms in Eq.~\ref{eq:inverse_dynamics}, causing $\mathcal{F}_l$ to contract in directions corresponding to mechanically disadvantaged configurations (near singularities, outstretched postures) while contracting less in directions corresponding to favorable postures (compact, elbow-bent configurations).
This deformation is continuous and monotone: $\mathcal{F}_{l'} \subseteq \mathcal{F}_l$ for $l' > l$.
High-payload trajectories must therefore lie in a nested family of shrinking manifolds---precisely the regime where distributional structure is most informative and instance-wise planning is most computationally expensive. 
Therefore, payload-conditioned trajectory generation can be viewed as learning a family of structured feasible trajectory distributions under different payload conditions.

\subsection{Structural Advantage of Flow Matching Over Diffusion for Payload Conditioning}
\label{subsec:fm_vs_diffusion}

\begin{figure}
\centering
\includegraphics[width=\columnwidth]{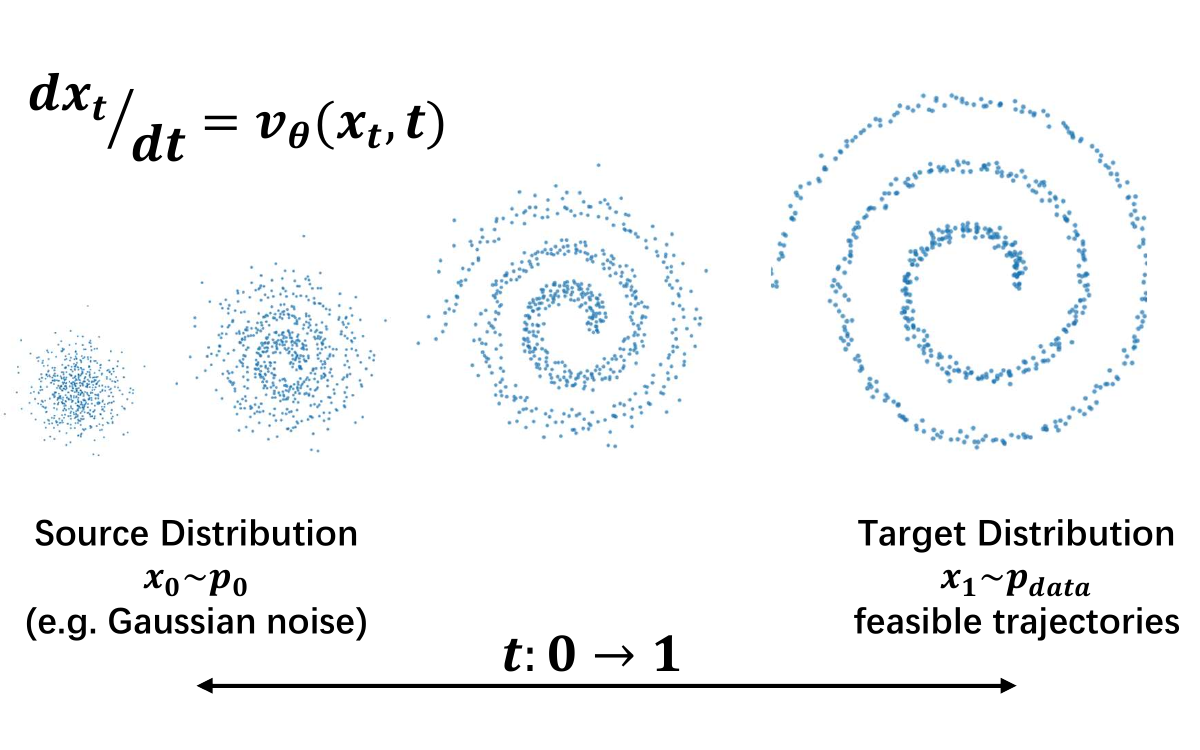}
\caption{Flow Matching learns a time-dependent velocity field that transports samples from a simple source distribution to the target data distribution}
\label{flow-matching}
\end{figure}

Fig~\ref{flow-matching} illustrates how a time-dependent velocity field transports samples from the base distribution to the target distribution. Since the distribution of feasible trajectories is inherently multi-modal, direct regression often leads to mode averaging and infeasible outputs \cite{ddim_for_traj}. 
Flow-Matching, however, builds a continuous transport process, that evolves a initial $X_0$ sampled from a base noise distribution over a normalized continuous time horizon $t \in [0,1]$ such that the terminal sample $X_1$ follows the target conditional distribution $p_{\text{data}}(X|c)$ \cite{flow-matching1}.

In flow matching, the velocity $v(X_t, t, c)$ of the intermediate state $X_t$ with condition $c$ specifies the instantaneous rate of change (direction and magnitude) of the state at that moment, following
\begin{equation}
\label{eq_in_sec2: flow_matching}
    \frac{dX_t}{dt} = v_{\theta}(X_t, t, c), t \in [0,1],
\end{equation}
where $t$ denotes the normalized flow time, with $t=0$ corresponding to the initial noise and $t=1$ to the generated trajectory. 
By numerically integrating Eq. \ref{eq_in_sec2: flow_matching} from $t=0$ to $t=1$ to solve the ODE and obtaining the state at $t=1$, we obtain $X_1$, which matches the target data distribution $p_{\text{data}}(X|c)$.

As the functional form of the velocity $v(X_t, t, c)$ is generally intractable to capture with an analytical expression, Conditional Flow-Matching employs a neural-network as backbone to predict the instantaneous velocity when given the intermediate state $X_t$, time $t$, and condition $c$, thereby parameterizing the velocity field \cite{flow-matching2}.
Neural networks provide universal function approximation, allow seamless integration of time and condition embeddings, and can be trained stably via supervised regression of target velocities. 

At the training stage, Flow-Matching trains the backbone model $f_\theta(\cdot)$ to learn the conditional velocity field $v(X, t, c)$. 
Flow-Matching builds intermediate states to obtain the derivative of them as ground-truth velocity, and minimize an $\ell_2$ Mean Square Error loss function between the predicted and target velocities.
At the inference stage, with the given condition $c$, Flow-Matching samples $X_0$ from the base noise distribution and solves the conditional ODE Eq. \ref{eq_in_sec2: flow_matching} numerically from $t=0$ to $t=1$ by leveraging the well-trained backbone to predict the velocity $v(X, t, c)$ for each instant. 
Thereby, the sample from the base noise distribution is transformed to the target data distribution $p_{\text{data}}(X|c)$.

\begin{proposition}[Monotone manifold approach under flow matching]
\label{prop:monotone}
Let $X_1 \in \mathcal{F}_l$ be a feasible trajectory and $X_0 \sim \mathcal{N}(0,I)$.
Under the linear interpolant $X_t = (1-t)X_0 + tX_1$, the distance from $X_t$ to the feasible manifold satisfies
\begin{equation}
\label{eq:proposition1}
  d(X_t,\,\mathcal{F}_l) \;\leq\; (1-t)\,d(X_0,\,X_1),
\end{equation}
i.e.,\ the linear interpolant is guaranteed to converge to the feasible trajectory structure as $t \in [0,1]$, with a linearly decreasing upper bound on its distance to the target set.
\end{proposition}

\begin{proof}
Since $X_1 \in \mathcal{F}_l$, the distance from $X_t$ to the feasible set is no greater than its distance to $X_1$:
\begin{equation}
d(X_t,\mathcal{F}_l) = \inf_{Y\in\mathcal{F}_l}\|X_t-Y\| \leq \|X_t-X_1\|.
\end{equation}

From the linear interpolant,
\begin{equation}
X_t-X_1 = (1-t)(X_0-X_1),
\end{equation}
and therefore
\begin{equation}
d(X_t,\mathcal{F}_l) \leq \|X_t-X_1\| = (1-t)\|X_0-X_1\|.
\end{equation}

Since $(1-t)\|X_0-X_1\| \rightarrow 0$ as $t\rightarrow1$ and $d(X_t, \mathcal{F}_l ) \geq 0 $, it follows that
\begin{equation}
\lim_{t\rightarrow1} d(X_t,\mathcal{F}_l)=0.
\end{equation}
\end{proof}

This formulation differs structurally from diffusion-based generative models. In diffusion with Denoising Diffusion Probabilistic Models (DDPM), the forward process progressively perturbs a data sample by Gaussian noise,
\begin{equation}
d\bigl(X_t^{\mathrm{diff}},\,\mathcal{F}_l\bigr)
  \approx \frac{\sqrt{1-\bar\alpha_t}}{\sqrt{\bar\alpha_t}}\|\epsilon\|,
\end{equation}
and generation requires reversing this corruption process through iterative denoising. In contrast, flow matching directly learns a continuous transport between the base and target distributions through a deterministic probability path with a closed-form velocity target. This difference leads to three practical properties:
\begin{enumerate}

\item \textbf{Direct Velocity Supervision}: 
Under the linear interpolant, the target velocity is given analytically by $u_t=X_1-X_0$, avoiding simulation of a forward stochastic process and providing a simple regression objective.

\item \textbf{Efficient Inference}: 
Flow matching generates trajectories by integrating the learned ODE with a relatively small number of function evaluations, whereas diffusion models typically require substantially more iterative denoising steps.

\item \textbf{Interpretable Transport Dynamics}: 
The learned velocity field explicitly describes how samples evolve from the base distribution toward the payload-conditioned trajectory distribution, enabling direct analysis of intermediate states and transport behavior.

\end{enumerate}

The resulting differences in trajectory feasibility, diversity, and inference efficiency are evaluated experimentally in Section~\ref{sec:experiments}.

\subsection{The Transport Problem}
\label{subsec:transport}

Let $c = (l, x^s, x^g)$ denote the generation condition, including payload, start and goal joint states.
The proposed conditional flow matching learns a time-varying vector field $v_\theta : \mathbb{R}^{K\times n} \times[0,1] \times \mathcal{C} \to \mathbb{R}^{K\times n}$ such that integrating the ODE
\begin{equation}
\label{eq:ode}
  \frac{dX_t}{dt} = v_\theta(X_t,\,t,\,c), \quad X_0 \sim \mathcal{N}(0,I),
\end{equation}
from $t=0$ to $t=1$ yields $X_1 \approx p_{\mathrm{data}}(X|c)$.
Our training (cf. Figure \ref{fig:pipeline}) minimizes
\begin{equation}
\label{eq:loss}
  \mathcal{L}_{\mathrm{FM}} = \mathbb{E}_{t,\,X_1,\,X_0} \bigl[\, \|X_1 - X_0 - v_\theta(X_t,t,c)\|_2^2\, \bigr],
\end{equation}
where the target velocity $X_1-X_0$ is available in closed form---unlike the diffusion score function, which requires approximation---making training simulation-free and numerically stable.

\subsection{Justification of the Evaluation Upper Bound $l_{\max}$}
\label{subsec:lmax}

Note that the evaluation payload mass upper bound $l_{\max}$ is determined by actuator physics. %, not convention.
Industrial servo motors are rated for continuous torque $\tau_{\mathrm{rated}}$ with peak capacity $\tau_{\mathrm{peak}} = 2.5\text{--}4\times\tau_{\mathrm{rated}}$ (ISO~9283~\cite{iso9283}).
The nominal payload $l_{\mathrm{nom}}$ corresponds to operation near $\tau_{\mathrm{rated}}$ averaged over the workspace.

For the Franka Research 3 (FR3) robot at $l = 9$ kg ($3 l_{\mathrm{nom}}$), joint~2 torque demand in the worst-case configuration reaches $47 \text{N $\cdot$ m}$, against a peak rating of $52\,\text{N $\cdot$ m}$ ~\cite{franka3_datasheet}.
The Payload Coverage Ratio (PCR) drops below 0.02 for all methods at this level, confirming that $l_{\max} = 3\,l_{\mathrm{nom}}$ brackets the physically reachable operating range for FR3. % and Richtech-v3.
For Universal Robot's UR5e, higher joint torque ratings~\cite{ur5e_datasheet} justify $l_{\max} = 5\,l_{\mathrm{nom}} = 25\,\text{kg}$, where PCR similarly approaches zero.

%% ============================================================
\section{Proposed FM-PCTG: Learning the Payload-Conditioned Manifold}
\label{sec:method}
%% ============================================================

\begin{figure*}[t]
\centering
\includegraphics[width=\textwidth]{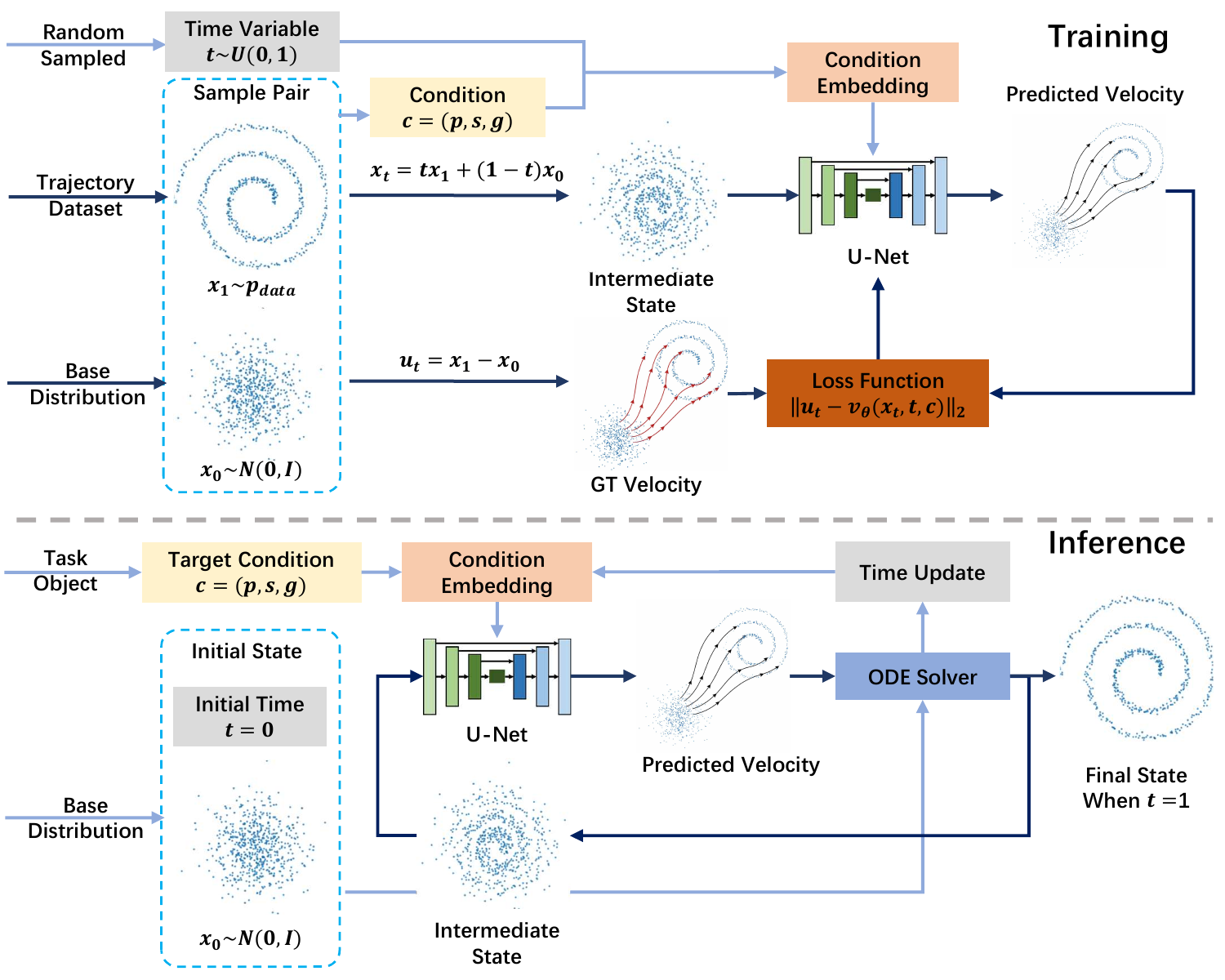}
\caption{%
\textbf{Pipeline of the proposed FM-PCTG.}
Training: residual trajectories with payload labels are used to construct
linear interpolants; a U-Net conditioned on payload via FiLM learns the
velocity field (Eq.~\ref{eq:loss}).
Inference: a Gaussian noise sample is integrated through 10 Euler steps of
the learned vector field, then inverse-residualised and smoothed to yield an
executable joint-space trajectory.
Architectural details and the Savitzky--Golay derivation appear in the
Supplementary Materials.}
\label{fig:pipeline}
\end{figure*}

Figure \ref{fig:pipeline} shows the detailed pipeline of the proposed FM-PCTG for payload-conditioned robot trajectory generation. 
FM-PCTG learns a conditional velocity field that transports noise samples to the payload-conditioned trajectory manifold in a single ODE integration, simultaneously achieving diversity in generation and faithfulness to
feasibility constraints.

\subsection{Residual Trajectory Parameterization}

We first enforce exact start/goal consistency by parameterizing the trajectory as
\begin{equation}
\label{eq:residual_full}
  x_k
  = \phi^s(\lambda_k)\,x^s
  + \phi^g(\lambda_k)\,x^g
  + \phi^r(\lambda_k)\,x^r_k,
\end{equation}
where $\lambda_k = k/(K{-}1)$ is normalized time, $\phi^s(\lambda) = 1-3\lambda^2 + 2\lambda^3$ and $\phi^g(\lambda) = 3\lambda^2-2\lambda^3$ are cubic Hermite basis functions satisfying $\phi^s(0)=\phi^g(1)=1$ and $\phi^s(1) = \phi^g(0)=0$, and $\phi^r(\lambda) = \lambda(1-\lambda)$ vanishes at both endpoints.
Then, FM-PCTG generates only the residual $X^r=[x^r_0,\ldots,x^r_{K-1}]^\top$; and we structurally guarantee boundary consistency without soft penalties, as detailly derived in the Supplementary Materials.
% Full derivation appears in the Supplementary Materials.

\subsection{Payload Embedding and Network Conditioning}

Payload is a continuous physical variable; the learned trajectory distribution must vary smoothly with $l$.
We encode payload using a Gaussian-Clip expansion with $J=64$ uniformly-spaced centers $\mu_j = j/(J{-}1)$ over normalized payload
$\tilde{l}=l/l_{\max}$ with bandwidth $\sigma$:

\begin{equation}
\label{eq:payload_encoding}
c_j(l) =
\begin{cases}
\displaystyle
\exp\!\left(-\frac{(\tilde{l}-\mu_j)^2}{2\sigma^2}\right),
  & \mu_j \leq \tilde{l} \\
0,
  & else
\end{cases},
\end{equation}
where $j = 0, \dots, J-1$ and collect these into a vector $c(l) \in \mathbb{R}^J$. 
We refer to the payload encoding used in FM-PCTG as Gaussian-CLIP.
Unlike sinusoidal encodings, the Gaussian-Clip is strictly localized and smooth, ensuring that the conditioning signal varies continuously and without oscillation across the payload range -- a physically motivated inductive bias.
We then project $c(l)$ through a multi(two, to be more specific)-layer perceptron (MLP) to produce a condition vector
$z_l \in \mathbb{R}^{512}$, which is injected into the backbone at every level via
Feature-wise Linear Modulation (FiLM)~\cite{film}:
\begin{equation}
  h_l' = \gamma(z_l)\odot h_l + \beta(z_l).
\end{equation}
The backbone is a 1D U-Net with four encoder--decoder levels (channels
64/128/256/512) and GroupNorm + GELU activations, as described in full details in the Supplementary Materials Section.
Following the temporal U-Net with FiLM conditioning established for visuomotor policy learning \cite{DP}, this multi-scale design captures both global motion structure (low-frequency posture sequencing) and local joint-level details (fine velocity scheduling).

\subsection{Dataset Construction and Augmentation}

We generate trajectories using cuRobo~\cite{curobo}, NVIDIA's GPU-accelerated robot motion planner, which enables high-throughput generation of diverse joint-space paths from the same start--goal pair. 
Dynamic feasibility is then evaluated in the high-fidelity rigid-body simulator MuJoCo ~\cite{mujoco}, which integrates the full inverse dynamics of Eq.~\ref{eq:inverse_dynamics} and provides the ground-truth torque signals used to label each trajectory.
For each start--goal pair per platform, we sample 30 intermediate waypoints and generate both midpoint-constrained trajectories $X^{\mathrm{mid}}$ and direct trajectories $X^{\mathrm{direct}}$.
After converting both to residual form, their residuals are linearly combined:
\begin{equation}
\label{eq:mixup}
  X^{\mathrm{modified}} = \alpha\,X^{\mathrm{mid}} + (1-\alpha)\,X^{\mathrm{direct}}, \alpha \in [0,1].
\end{equation}

\begin{figure}[h]
\centering
\includegraphics[width=1\columnwidth]{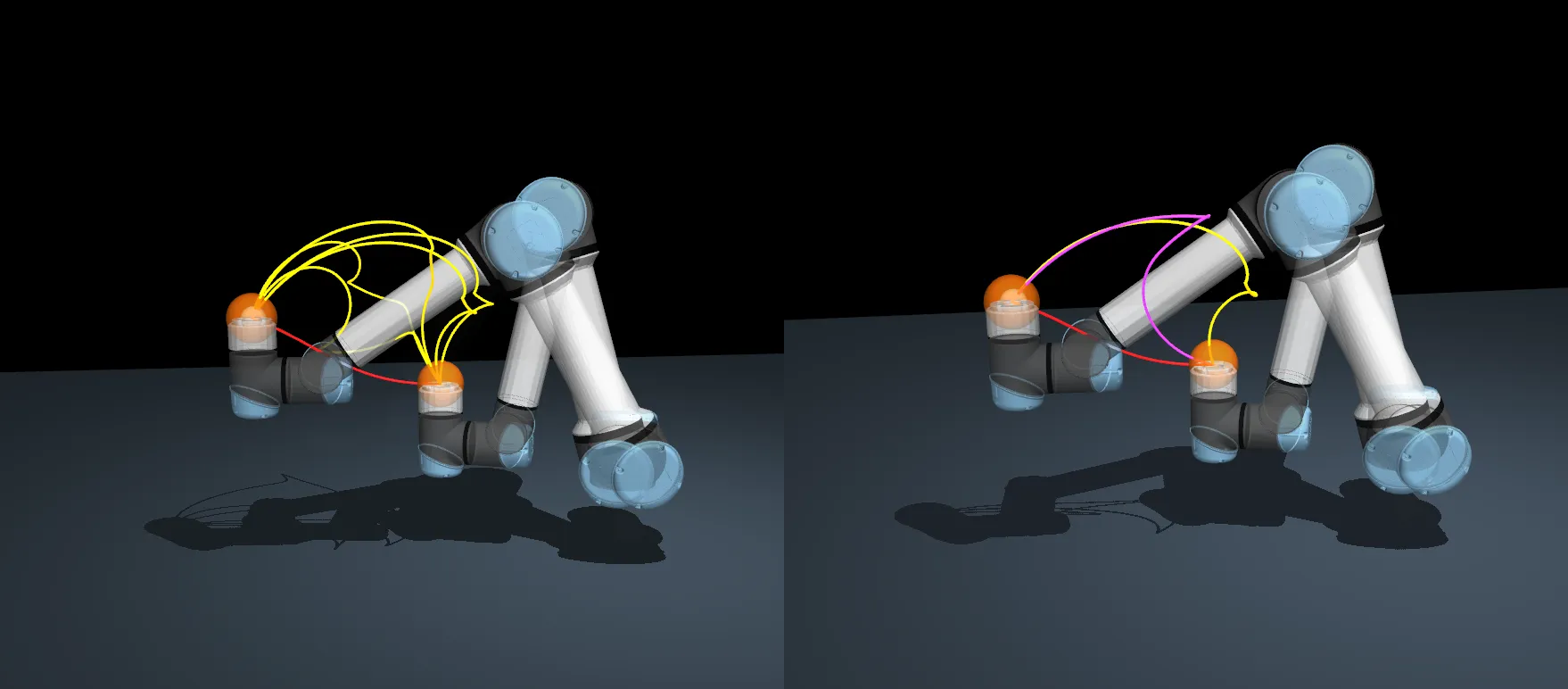}
\caption{Training-trajectory construction for one UR5e start--goal
pair. Orange markers indicate the start and goal positions of the
end effector. (a) The red curve shows the direct cuRobo path. Each
yellow curve shows a candidate path through a different sampled
waypoint. (b) One yellow candidate is shown together with the red
reference path. The magenta curve shows the end-effector path obtained
after mixing their joint-space residuals according to
Eq.~\ref{eq:mixup}, reconstructing the joint trajectory, and smoothing
it with a B-spline.}
\label{fig:robot_traj}
\end{figure}

After residual mixing, the resulting trajectories were fitted with B-splines to improve their smoothness. 
The three trajectories with highest payload per start--goal pair are retained, yielding approximately 25,000 training samples per platform. Figure~\ref{fig:robot_traj} illustrates this procedure for one UR5e start--goal pair. 
Panel~(a) shows how the choice of intermediate waypoint changes the end-effector path, and panel~(b) shows one reconstructed trajectory alongside the two paths used to construct it. 
We apply the same procedure to FR3 and DEX.
This augmentation will turn out to be essential: removing it ($\alpha=0$) degrades Rated Payload (RP) on FR3 from $6.44\,\text{kg}$ to $3.10\,\text{kg}$ (Table~\ref{tab:ablation}). 

\subsection{Inference and Post-processing}

At inference time, FM-PCTG samples $X_0 \sim \mathcal{N}(0,I)$, integrates Eq.~\ref{eq:ode} using the Euler method with $T=10$ steps, and applies the inverse residualisation map to recover the full trajectory.
A Savitzky--Golay filter then estimates smooth joint velocities and accelerations for robot execution (derivation in Supplementary Materials).
FM-PCTG generated a trajectory in 10.63~ms on average using an NVIDIA RTX 6000 GPU and 10 Euler steps. CuRobo took 20.96~ms on the GPU. 
The CPU-based planners CHOMP and OMPL RRTConnect took 531.8~ms and 13.46~ms, respectively.

% %% ============================================================

\section{Experiments}
\label{sec:experiments}
%% ============================================================

\subsection{Experimental Setup}

\begin{figure}[h]
\centering
\includegraphics[width=\columnwidth]{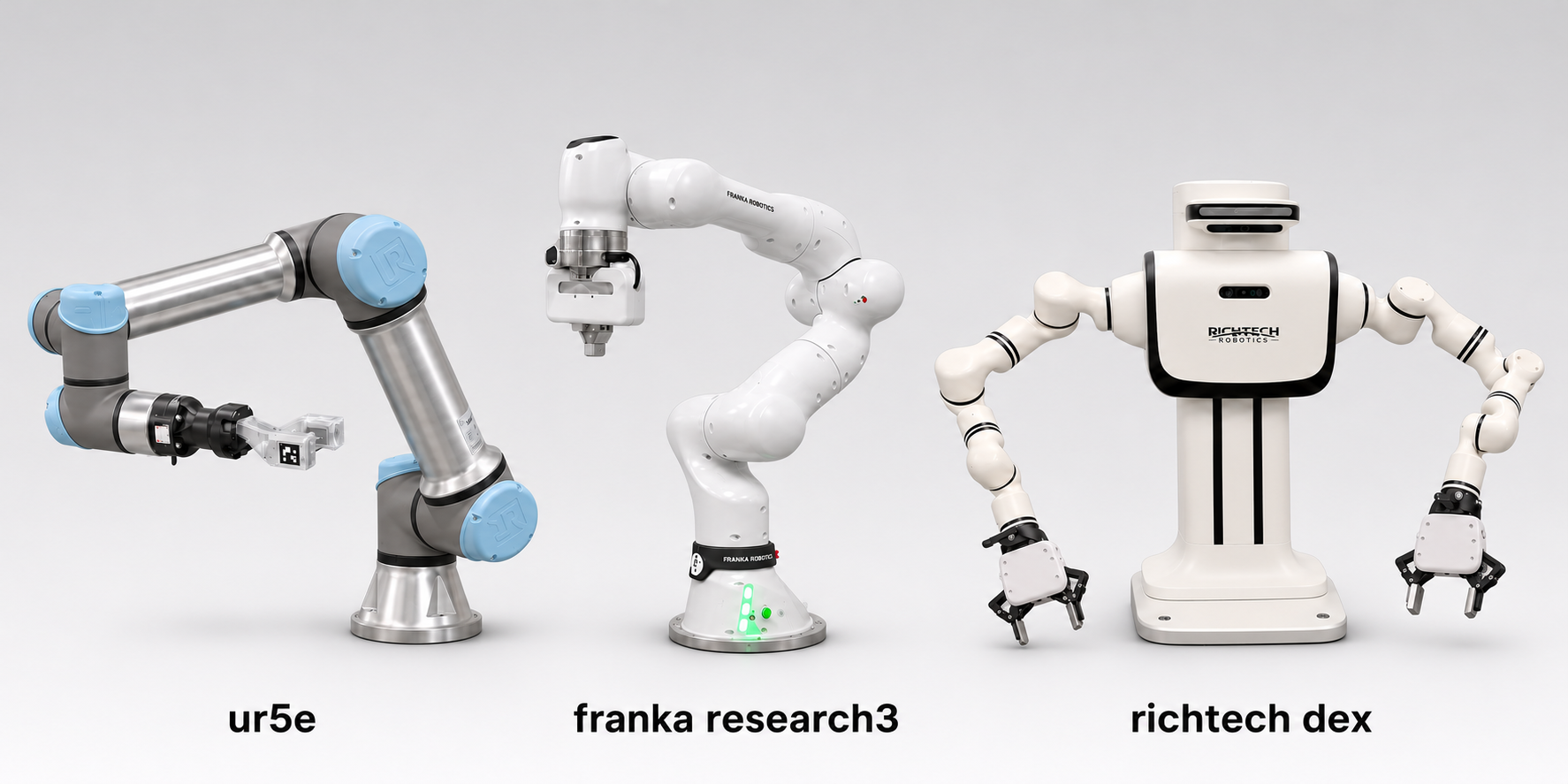}
\caption{The three platforms: UR5e (6-DOF, $l_{\mathrm{nom}}=5\,\text{kg}$), Franka Research~3 (7-DOF, $l_{\mathrm{nom}} = 3\, \text{kg}$), and DEX (6-DOF per arm, $l_{\mathrm{nom}}=5\,\text{kg}$).}
\label{fig:robots}
\end{figure}

Fig~\ref{fig:robots} shows the three robot platforms used in the simulation benchmark. For each of the three platforms (FR3, UR5e, DEX), we sampled 500 start--goal pairs uniformly from the collision-free reachable workspace, spanning a range of arm extension, elbow posture, and angular displacement.
Simulation evaluation used uJoCo~\cite{mujoco} inverse dynamics with full URDF models.
Real-world validation on the DEX used calibrated dead weights at the end effector; feasibility was assessed by joint torque monitoring via the controller backend.

We benchmark the proposed method against the well-known baselines: CuRobo~\cite{curobo}, Covariant Hamiltonian Optimization for Motion Planning (CHOMP) ~\cite{cite14-CHOMP}, Pilz Industrial Motion Planner ~\cite{pilz},
Open Motion Planning Library/RRT-Connect~\cite{ompl,cite13-RRT-Connect}.
For the diffusion comparison, we trained DDPM-PCTG using the same data, backbone, payload conditioning, and endpoint-constrained trajectory representation as FM-PCTG.
All experiments were conducted on a PC equiped with a NVIDIA RTX~6000 Blackwall GPU, Intel i9-14900K CPU, Ubuntu~22.04; an Adam optimizer with $\mathrm{lr}=10^{-3}$, batch 32, 921 epochs.

\subsection{Evaluation Metrics}

\begin{figure}[h]
\centering
\includegraphics[width=\columnwidth]{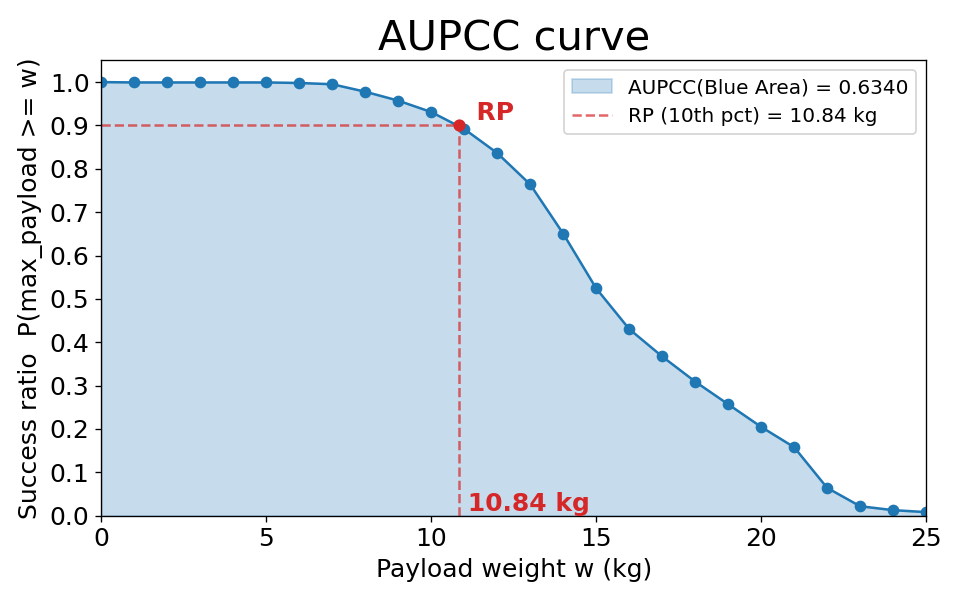}
\caption{AUPCC (normalized area under the Payload Coverage Curve, blue region)
and Rated Payload (RP: maximum payload achievable in 90\% of start--goal
pairs).}
\label{fig:aupcc}
\end{figure}

For each start--goal pair, let $\hat{l}_i$ be the largest payload at which the method generates a trajectory in $\mathcal{F}_l$.
Because the maximum feasible payload can vary substantially across start–goal pairs, reporting a single maximum payload does not capture how consistently a trajectory-generation method supports increasing payloads across the task distribution. 
To characterize both overall payload capability and reliable task coverage, we introduce the Payload Coverage Ratio $\mathrm{PCR}(l) \triangleq  N_s^{-1}\sum_i \mathbf{1}(\hat{l}_i \geq l)$, the Area Under the Payload Coverage Curve (AUPCC): 
\begin{equation}
  \mathrm{AUPCC} \triangleq  \frac{1}{l_{\max}}\int_0^{l_{\max}}\mathrm{PCR}(l)\,dl,
\end{equation}
and the Rated Payload $\mathrm{RP} \triangleq \sup\{l : \mathrm{PCR}(l) \geq 0.9\}$.
Sensitivity of both metrics to $l_{\max}$ is characterized in the Supplementary Materials; metric validation against quasi-static load tests is in Section~\ref{subsec:sim2real}.

\subsection{Simulation Results}

\begin{figure}[h]
\centering
\includegraphics[width=1\columnwidth]{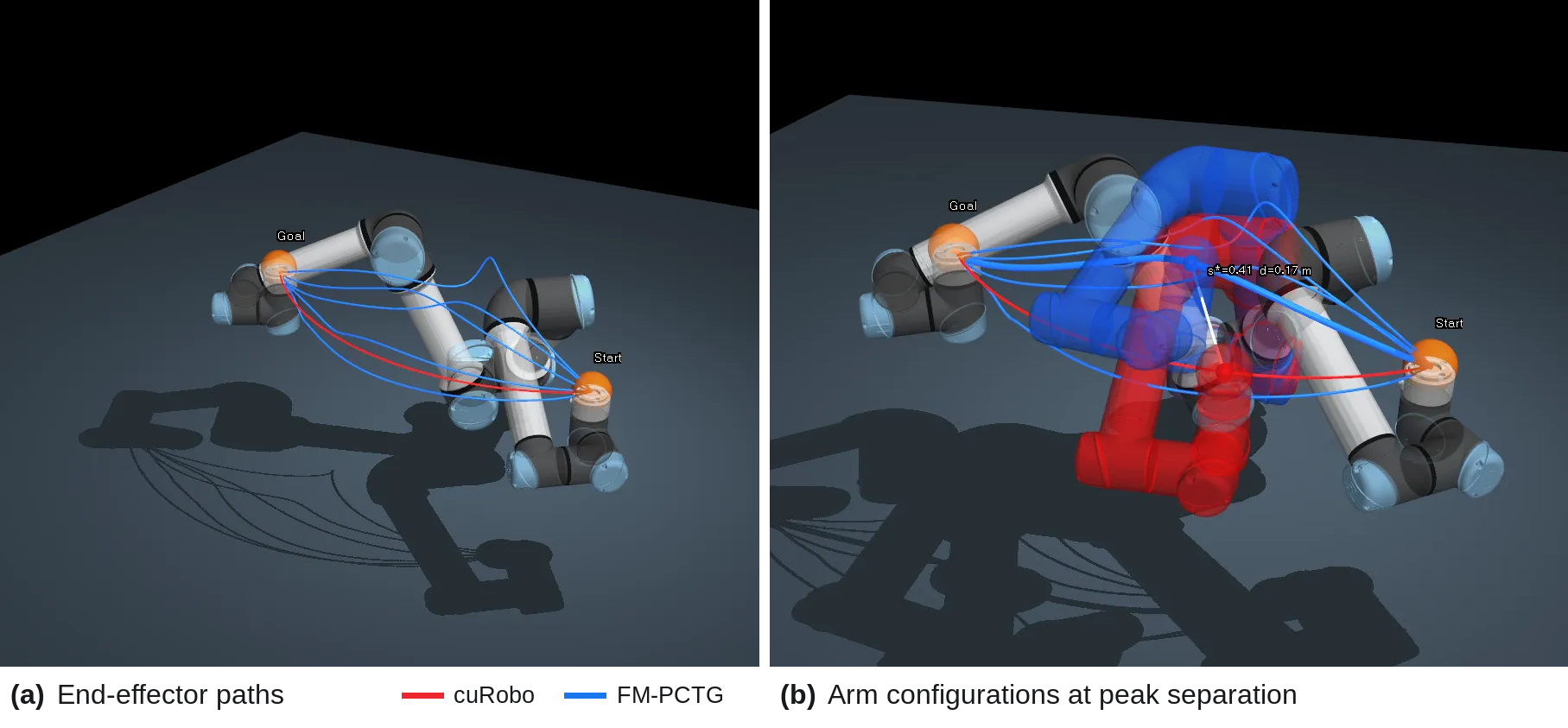}
\caption{End-effector paths and arm configurations for one UR5e start--goal pair in MuJoCo. 
(a) The red curve shows the cuRobo path.
Each blue curve shows one FM-PCTG path between the same start and goal positions (orange markers). 
(b) The translucent red and blue arms show the cuRobo and selected FM-PCTG configurations at normalized time $s^\star=0.41$.
The thick blue curve identifies the selected FM-PCTG path. 
The white segment marks the maximum distance between the two end-effector positions at matching normalized times ($0.17\, \mathrm{m}$).}
\label{fig:ur5e_planner_comparison}
\end{figure}

Tables~\ref{tab:fr3}--\ref{tab:Richtech-v3} report AUPCC and RP across all platforms
and methods.
We observe that FM-PCTG achieves the highest AUPCC and RP on all three platforms.
The margin is largest on FR3, where 7-DOF kinematic redundancy gives the model more geometric degrees of freedom for torque redistribution.
On UR5e, FM-PCTG improves AUPCC by 3.6\% to 6.2\% and RP by 4.0\% to 4.2\% over the MoveIt-based planners. 
The gains over CuRobo are larger, reaching 34.5\% in AUPCC and 36.1\% in RP. 
On UR5e, FM-PCTG achieved an AUPCC of 0.635 and an RP of 10.745 kg, compared with 0.624 and 10.460 kg for DDPM-PCTG.
Figure~\ref{fig:ur5e_planner_comparison}(a) illustrates this comparison for one UR5e task. The cuRobo and FM-PCTG end-effector paths connect the same endpoints along different routes. 
For the pair highlighted in panel~(b), the end-effector positions are farthest apart at 41\%
of the motion duration, with a separation of $0.17\,\mathrm{m}$.

\begin{table}[h]
\centering
\caption{FR3: $l_{\mathrm{nom}}=3\,\text{kg}$, $l_{\max}=9\,\text{kg}$. }
\label{tab:fr3}
\begin{tabular*}{\linewidth}{@{\extracolsep{\fill}} l c c }
\toprule
Method & AUPCC & RP (kg)  \\
\midrule
CuRobo~\cite{curobo}       & 0.433 & 2.094  \\
CHOMP~\cite{cite14-CHOMP}  & 0.678 & 5.465  \\
PILZ~\cite{pilz}           & 0.566 & 4.164  \\
OMPL~\cite{ompl}           & 0.678 & 5.465  \\
DDPM-PCTG                  & 0.688 & 3.898  \\
\textbf{FM-PCTG (ours)}    & \textbf{0.758} & \textbf{6.440}\\
\bottomrule
\end{tabular*}
\end{table}

\begin{table}[h]
\centering
\caption{UR5e: $l_{\mathrm{nom}}=5\,\text{kg}$, $l_{\max}=25\,\text{kg}$.}
\label{tab:ur5e}
\begin{tabular*}{\linewidth}{@{\extracolsep{\fill}} l c c}
\toprule
Method & AUPCC & RP (kg) \\
\midrule
CuRobo  & 0.472 & 7.893  \\
CHOMP   & 0.613 & 10.316   \\
PILZ    & 0.613 & 10.315    \\
OMPL    & 0.598 & 10.329   \\
DDPM-PCTG & 0.624 & 10.460 \\
\textbf{FM-PCTG} & \textbf{0.635} & \textbf{10.745}  \\
\bottomrule
\end{tabular*}
\end{table}

\begin{table}[h]
\centering
\caption{DEX: $l_{\mathrm{nom}}=5\,\text{kg}$, $l_{\max}=15\,\text{kg}$.}
\label{tab:Richtech-v3}
\begin{tabular*}{\linewidth}{@{\extracolsep{\fill}} l c c}
\toprule
Method & AUPCC & RP (kg) \\
\midrule
CuRobo  & 0.507 & 6.571 \\
CHOMP   & 0.377 & 3.183 \\
PILZ    & 0.424 & 4.271 \\
OMPL    & 0.377 & 3.160 \\
DDPM-PCTG & 0.524 & 7.070 \\
\textbf{FM-PCTG} & \textbf{0.526} & \textbf{7.076} \\
\bottomrule
\end{tabular*}
\end{table}

\textbf{Comparison with payload-conditioned diffusion.} 
Both FM-PCTG and Pasricha et al.~\cite{ddim_for_traj} explicitly model payload-conditioned trajectory distributions. 
Diffusion uses iterative denoising, whereas FM-PCTG integrates a learned velocity field using 10 Euler steps, motivated by the monotone approach property of the linear interpolant established in Proposition~\ref{prop:monotone}.
Our reimplementation of Pasricha et al.\ did not reliably satisfy the prescribed start--goal conditions under our evaluation protocol, preventing a reliable quantitative comparison.
We therefore construct DDPM-PCTG by replacing flow matching with DDPM while retaining the same data, backbone, conditioning, trajectory representation, and evaluation pipeline.
The RP advantage of FM-PCTG was largest on FR3 (6.440 vs. 3.898 kg), smaller on UR5e (10.745 vs. 10.460 kg), and negligible on the third platform (7.076 vs. 7.070 kg).

\subsection{Real-World Validation and Sim-to-Real Analysis}
\label{subsec:sim2real}

\begin{figure}[h]
\centering
\includegraphics[width=\columnwidth]{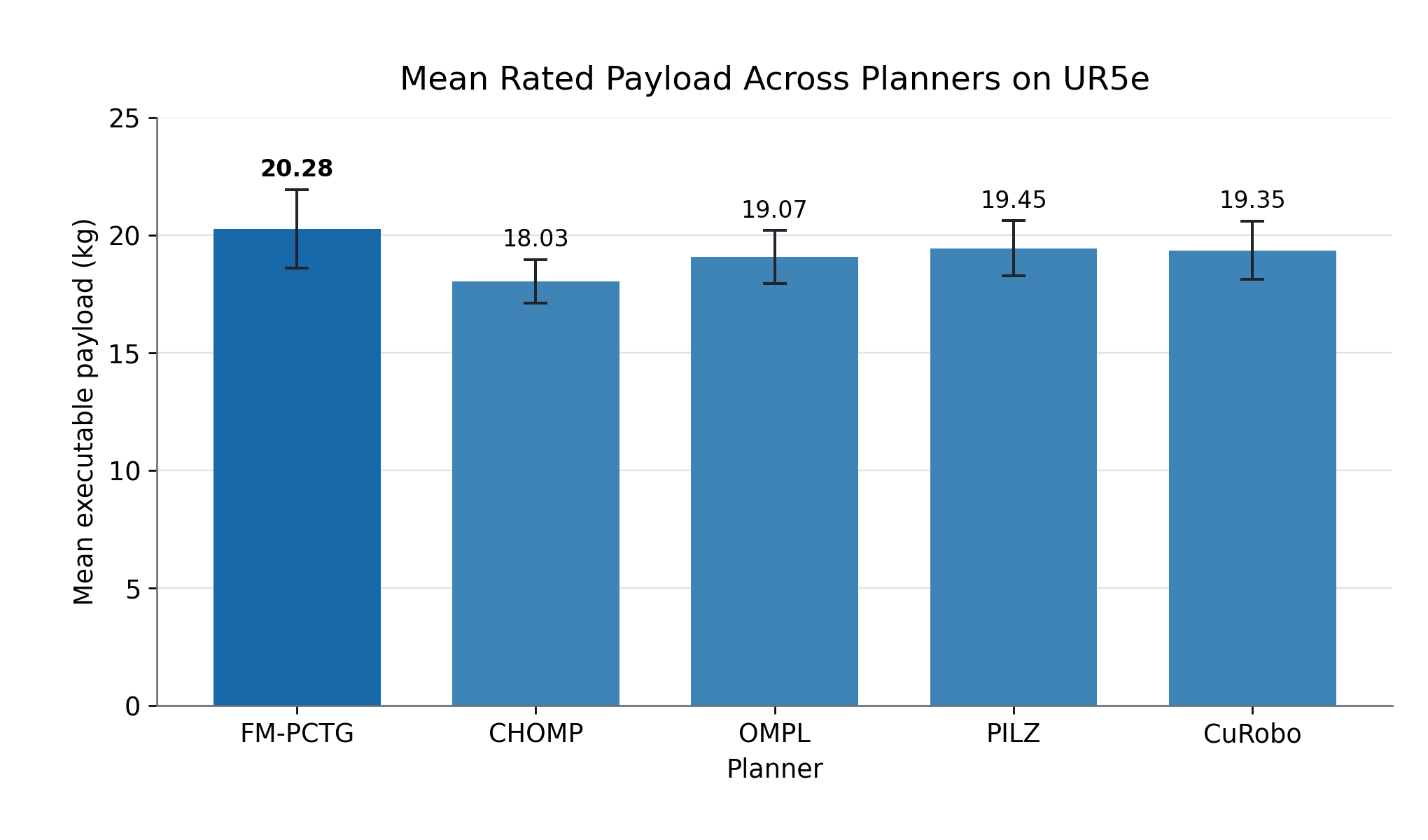}
\caption{Mean achieved payload on physical UR5e hardware.
FM-PCTG achieves the highest mean ($20.28\,\text{kg}$) and the highest minimum ($17.7\,\text{kg}$), indicating improved robustness across diverse start--goal pairs.}
\label{fig:ur5e_real_world}
\end{figure}

Physical experiments were conducted on the UR5e and DEX platforms. On the UR5e platform, 65 experimental sets comprising 325 distinct trajectories were evaluated. Each trajectory was tested five times, and the mean executable payload
across the five trials was used for analysis. 
On UR5e, FM-PCTG achieved a mean payload of 20.28~kg, as estimated from measured motor currents. 
This was 4.3\% higher than Pilz (19.45~kg), the strongest baseline by mean payload. Gains across the four baselines ranged from 4.3\% to 12.5\% (Table~\ref{tab:ur5e_physical} and Fig.~\ref{fig:ur5e_real_world}).

\begin{figure}[h]
\centering
\includegraphics[width=\columnwidth]{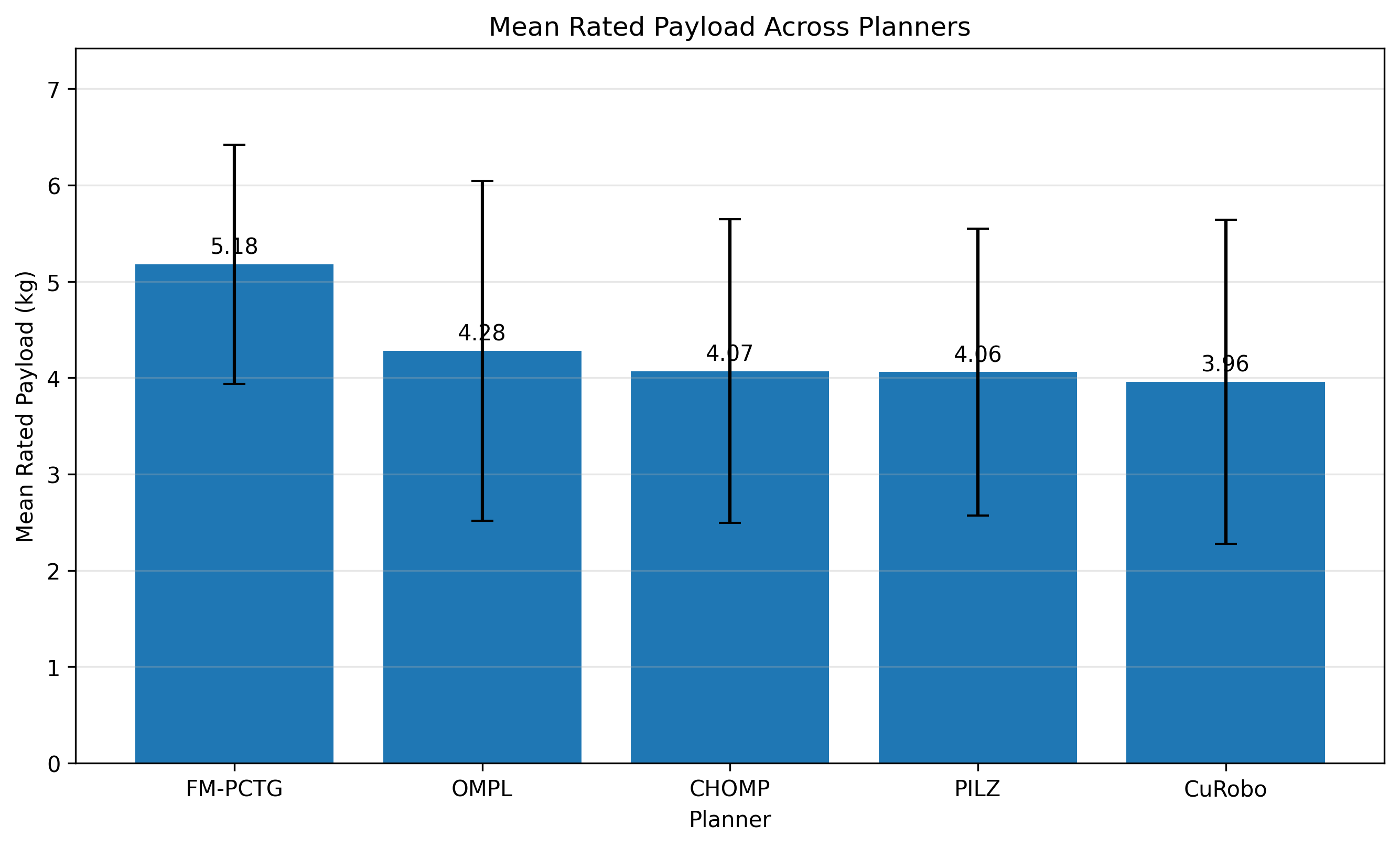}
\caption{Mean achieved payload on physical DEX hardware.
FM-PCTG achieves the highest mean ($5.18\,\text{kg}$) and the highest minimum ($3.7\,\text{kg}$), indicating improved robustness across diverse start--goal pairs.}
\label{fig:dex_real_world}
\end{figure}

On DEX, FM-PCTG achieved a mean executable payload of 5.18~kg, 21.0\% higher than OMPL (4.28~kg), the strongest baseline on this platform. 
Gains across the four baselines ranged from 21.0\% to 30.8\% (Table~\ref{tab:Richtech-v3_physical} and Fig.~\ref{fig:dex_real_world}). 
FM-PCTG achieved the highest or joint-highest executable payload in all ten experiments.

\begin{table}[t]
\centering
\caption{Physical experiment results on the UR5e platform.}
\label{tab:ur5e_physical}
\begin{tabular*}{\linewidth}{@{\extracolsep{\fill}} l c c}
\toprule
Method & Mean payload & Gain in mean payload  \\
 &  (kg) &  (\%) \\
\midrule
CHOMP            & 18.03 & 12.5\% \\
OMPL             & 19.07 & 6.3\% \\
PILZ             & 19.45 & 4.3\% \\
cuRobo           & 19.35 & 4.8\% \\
\textbf{FM-PCTG} & \textbf{20.28} & --- \\
\bottomrule
\end{tabular*}
\end{table}

\begin{table}[t]
\centering
\caption{Physical experiment results on the DEX platform.}
\label{tab:Richtech-v3_physical}
\begin{tabular*}{\linewidth}{@{\extracolsep{\fill}} l c c}
\toprule
Method & Mean payload & Gain in mean payload  \\
 & (kg) &  (\%) \\
\midrule
CHOMP            & 4.07 & 27.3\%\\
OMPL             & 4.28 & 21.0\%\\
PILZ             & 4.06 & 27.6\%\\
cuRobo           & 3.96 & 30.8\%\\
\textbf{FM-PCTG} & \textbf{5.18} & - \\
\bottomrule
\end{tabular*}
\end{table}

\textbf{Sim-to-real gap.}
Across the 65 matched UR5e trajectory groups, MuJoCo predicted a mean maximum feasible payload of $23.31\,\mathrm{kg}$ for FM-PCTG, while the payload inferred from measured motor current averaged $20.28\,\mathrm{kg}$, a reduction of $3.03\,\mathrm{kg}$ ($13.0\%$).
FM-PCTG retained the highest hardware-derived mean, exceeding CHOMP, OMPL, PILZ, and CuRobo by $12.5\%$, $6.3\%$, $4.3\%$, and $4.8\%$, respectively. 
The simulation-to-hardware difference varied across planners: CHOMP, OMPL, and PILZ showed reductions of $4.09$, $3.06$, and $2.67\, \mathrm{kg}$, respectively, whereas CuRobo's hardware-derived estimate exceeded its MuJoCo prediction by $4.40\, \mathrm{kg}$.

Two physical mechanisms drive the gap: (1)~transient torque fluctuations from the closed-loop servo controller's tracking-error compensation, absent from quasi-static inverse dynamics; and (2)~unmodeled friction, backlash, and temperature-dependent derating.
FM-PCTG's superior sim-to-real robustness is attributed to implicit torque margin buffering: generated trajectories carry larger margins in simulation, so that hardware-induced reductions are more likely absorbed while remaining feasible.

\subsection{Failure Mode Analysis}

FM-PCTG fails in three identifiable regimes with distinct physical causes:

\textbf{Geometric workspace constraints.}
In 60 of the 108 failed trajectory--payload evaluations (55.6\%), the generated trajectory involved contact between non-adjacent robot links. 
Across these 60 evaluations, we identified 1,578 waypoints with self-collision.
The resulting MuJoCo contact forces increase the estimated joint torques, leading to torque-limit violations at multiple waypoints and reducing the estimated additional payload capacity to zero.
Frame-level analysis identified 1,578 affected waypoints across 60 failed trajectory--payload evaluations.
These self-collision cases account for approximately 55.6\% ($60/108$) of all failed evaluations and can be detected before execution by applying geometric collision checks prior to torque-margin evaluation in the post-processing stage.

\textbf{Near-empty manifold at extreme payload.}
At $l$ near $l_{\max}$, the feasible manifold shrinks to near-zero volume.
On FR3 at $l > 8\,\text{kg}$, PCR drops below $0.10$ for all methods, indicating insufficient training data near the manifold boundary.
These failures are characterized by high variance across generated trajectories and low pairwise feasibility correlation.

\textbf{Out-of-distribution start--goal pairs.}
Pairs with angular displacements $>2.5\, \text{rad}$ in a single joint fall outside the training distribution, producing trajectories with large Savitzky--Golay corrections and non-monotone velocity profiles.
Mitigation: pre-execution screening against the training distribution boundary, or via-point insertion to decompose large-displacement tasks.

\subsection{Ablation Study}

\begin{table}[h]
\centering
\caption{FR3 ablation on midpoint mixing ratio $\alpha$,
$l_{\max}=9\,\text{kg}$}
\label{tab:ablation}
\begin{tabular*}{\linewidth}{@{\extracolsep{\fill}} c c c}
\toprule
$\alpha$ & AUPCC & RP (kg) \\
\midrule
0   & 0.473 & 3.097 \\
0.1 & 0.737 & 6.397 \\
0.5 & 0.724 & 6.143 \\
0.8 & \textbf{0.758} & \textbf{6.440} \\
1.0 & 0.705 & 5.562 \\
\bottomrule
\end{tabular*}
\end{table}

Data augmentation is the single most impactful component: removing it ($\alpha=0$) degrades RP by 52\% on FR3.
Within $\alpha \in [0, 1.0]$, performance is relatively insensitive to the exact ratio, indicating that the benefit is workspace coverage diversity rather than any specific trajectory interpolation.

\begin{table}[t]
\centering
\caption{Payload encoding ablation on FR3.}
\label{tab:payload_encoding_ablation}
\begin{tabular}{lcc}
\hline
Payload encoding & AUPCC  & RP (kg)  \\
\hline
One-hot              & 0.735 & 6.202\\
Gaussian             & 0.741 & 6.221\\
Gaussian-CLIP (ours) & 0.758 & 6.440\\
\hline
\end{tabular}
\end{table}

We next examine how the representation of the target payload affects the trajectories generated by FM-PCTG. 
We compare one-hot, Gaussian, and Gaussian-Clip encoding methods while keeping the training data, network backbone, and sampling budget fixed. We evaluate all three variants on the same FR3 start--goal pairs and target payloads. 
Table~\ref{tab:payload_encoding_ablation} reports AUPCC over the evaluated payload range and RP at 90\% task coverage.
Relative to the Gaussian encoding, Gaussian-CLIP changed AUPCC by 2.2\% and RP by 0.219 kg.

\subsection{Analysis of Learned Transport Dynamics}

\begin{figure}[htbp]
\centering
\includegraphics[width=\columnwidth]{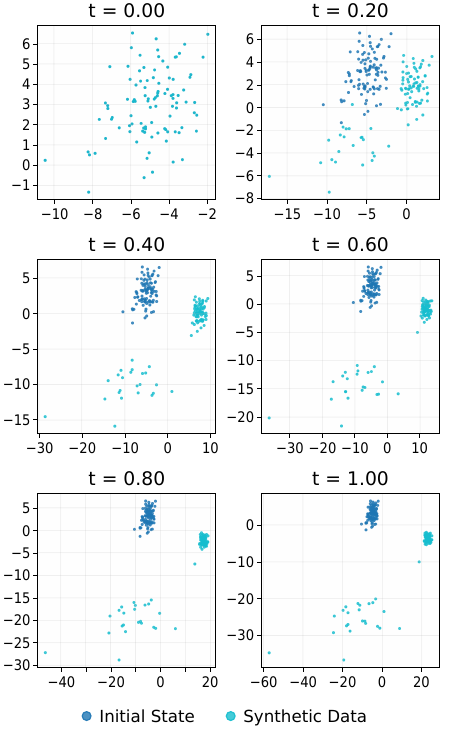}
\caption{PCA visualization of trajectory ensemble evolution during FM-PCTG
transport.
At $t=0$, samples are dispersed as Gaussian noise; by $t=1$ they concentrate onto two distinct clusters---the elbow-up and elbow-down solution branches of the 7-DOF FR3---consistent with the multi-modal structure of $\mathcal{F}_l$.}
\label{fig:PCA_1}
\end{figure}

\begin{figure}[htbp]
\centering
\includegraphics[width=\columnwidth]{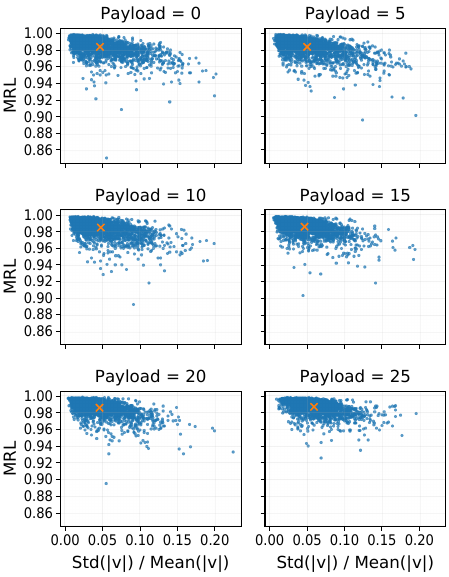}
\caption{Mean Resultant Length (MRL) vs.\ velocity-magnitude Standard-Deviation-to-Mean (SDM) ratio for 100 generated paths at six payload levels.
High MRL ($>$0.9) and low SDM ($<$0.15) across all conditions confirm that the learned field maintains directional coherence and magnitude stability---a necessary condition for accurate 10-step Euler integration.}
\label{fig:mrl-std}
\end{figure}

\begin{figure}[h]
\centering
\includegraphics[width=\columnwidth]{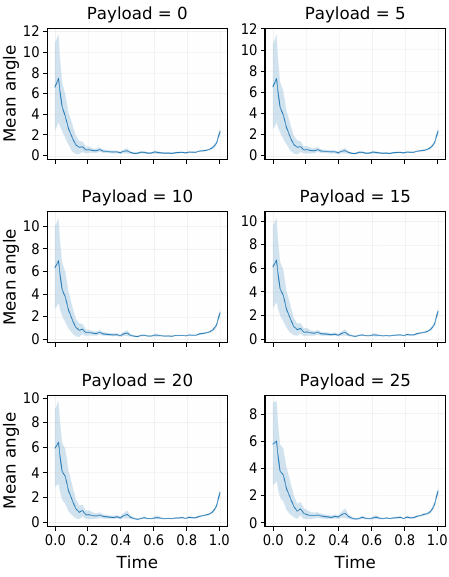}
\caption{Mean angular change between consecutive velocity vectors along the
transport timeline.
Small, stable values confirm temporal smoothness of the learned field across
all payload conditions.}
\label{fig:mean_std_angle}
\end{figure}

\begin{figure}[h]
\centering
\includegraphics[width=\columnwidth]{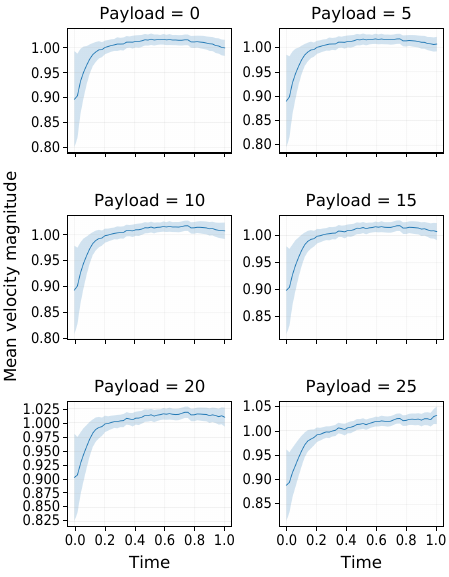}
\caption{normalized velocity magnitude evolution during FM-PCTG transport.
The near-constant profile across all payload conditions confirms that the learned field approximates uniform-speed transport, consistent with optimal transport theory and the linear interpolant of Eq.~\ref{eq:loss}.}
\label{fig:mean_std_velocity}
\end{figure}

The principal component analysis (PCA)  visualization (Fig.~\ref{fig:PCA_1}) confirms that generated samples evolve from isotropic Gaussian noise toward two distinct clusters corresponding to the elbow-up and elbow-down solution branches of the FR3.
The mean resultant length (MRL) and standard-deviation-to-mean ratio (SDM) of the velocity magnitude analysis (Fig.~\ref{fig:mrl-std}) shows path-wise MRL consistently above 0.9 and SDM below 0.15 across all payload conditions, confirming that the learned velocity field maintains directional coherence throughout transport---a necessary condition for accurate integration with only 10 Euler steps.
Crucially, the distributions under different payload conditions are nearly superimposed, indicating that payload conditioning changes the \emph{destination} of transport (which branch of $\mathcal{F}_l$) without disrupting the \emph{dynamics} of transport (how the field evolves in time).
This property justifies a single shared backbone across all payload levels rather than payload-specific models. 
Fig.~\ref{fig:mean_std_angle} tracks the change in direction between consecutive velocity vectors during generation.
Fig.~\ref{fig:mean_std_velocity} shows how their mean magnitude evolves over the same interval.

\section{Physical Interpretation of What the Model Learns}
\label{sec:physical_interpretation}

To connect the learned trajectory distribution with robot dynamics, we examine how payload-conditioned trajectories approach actuator torque limits. 
The analysis uses the same start--goal pairs on FR3 at five payloads, corresponding to 0.5, 1.0, 1.5, 2.0, and 2.5 times its nominal payload of 3~kg. 
Trajectories are generated separately for each payload and evaluated under that same payload. This therefore characterizes the output of the conditioned model. 
We focus on the identity of the limiting actuator, joint-space motion characteristics, and the distribution of available torque margins. 
These observations provide a physical interpretation of the generated trajectories.

\subsection{Binding Constraint Identification}
\label{subsec:binding_constraints}

To characterize actuator loading within a trajectory, we define the Torque Margin Fraction for joint $i$ as
\begin{equation}
\label{eq:torque_margin_fraction}
\mathrm{TMF}_i(X,l)=1-\frac{\max_k|\tau_{k,i}(X,l)|}{\tau_{\max,i}}.
\end{equation}
A positive value indicates unused torque capacity, while a negative value indicates a limit violation; this definition applies equally to feasible trajectories, in which no actuator necessarily reaches its limit. 
At the trajectory level, peak utilization is $U(X, l) = 1 - \min_i \text{TMF}_i(X, l)$, with torque feasibility corresponding to $U \leq 1$. 
The most constrained joint at a given payload is identified as the one with the smallest $\text{TMF}_i$ --- equivalently, the highest utilization.

\begin{figure*}[t]
\centering
\includegraphics[width=\textwidth]{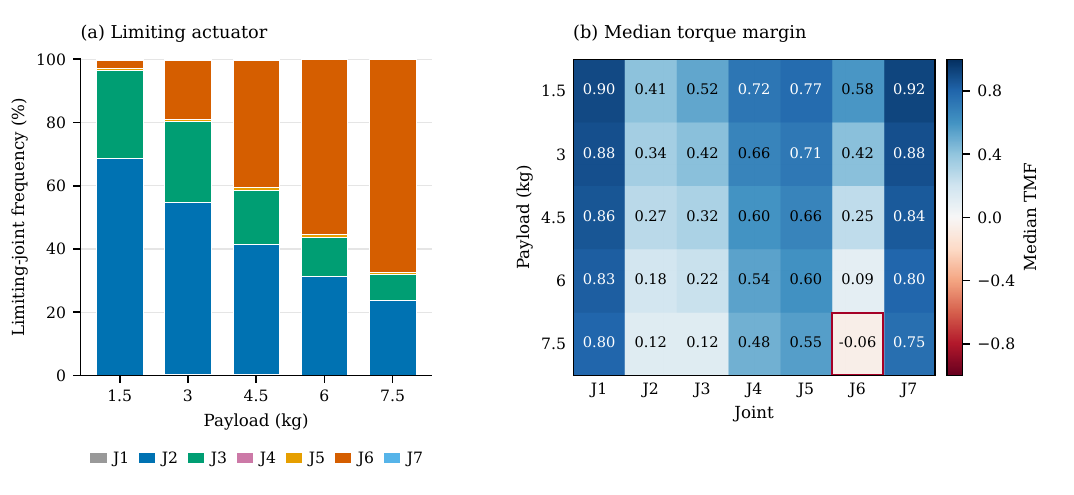}
\caption{Payload-dependent limiting actuators and torque margins on FR3, based on 906 trajectories at each payload.
(a) Frequency with which each joint has the largest temporal peak of normalized torque; exact ties are assigned to the first joint.
(b) Median per-joint Torque Margin Fraction (TMF), computed across trajectories after taking the temporal peak for each trajectory and joint.
Zero denotes the torque limit; negative median margins are outlined in red.
All evaluated trajectories, including finite outliers, are retained.}
\label{fig:payload_binding_margin}
\end{figure*}

As shown in Fig.~\ref{fig:payload_binding_margin}(a), the dominant constraint changes substantially with payload. 
At 1.5~kg, joint 2 is the most constrained actuator in 68.3\% of trajectories, while joint 6 accounts for only 2.5\%. 
At 7.5~kg, these proportions become 23.6\% and 67.2\%, respectively. 
The transition is gradual: joints 2 and 6 are almost equally likely to be limiting at 4.5~kg, after which joint 6 becomes dominant. 
Increasing payload therefore does not simply intensify a fixed bottleneck; it changes which actuator most strongly restricts the generated motion.

This distinction is particularly important because the actuator limits are unequal. 
Joints 1--4 have torque limits of $87~\mathrm{N\,m}$, while joints 5--7 have limits of $12~\mathrm{N\,m}$. 
A joint can therefore become limiting without carrying the largest absolute torque. 
At 7.5~kg, joint 6 exceeds its limit in 70.3\% of all trajectories and is involved in 93.1\% of torque-infeasible cases. 
These results identify joint 6 as the principal high-payload limitation of the evaluated trajectory family.

\subsection{Joint Motion and Torque Demand Across Payloads}
\label{subsec:joint_space_geometry}

\begin{figure*}[t]
\centering
\includegraphics[width=\textwidth]{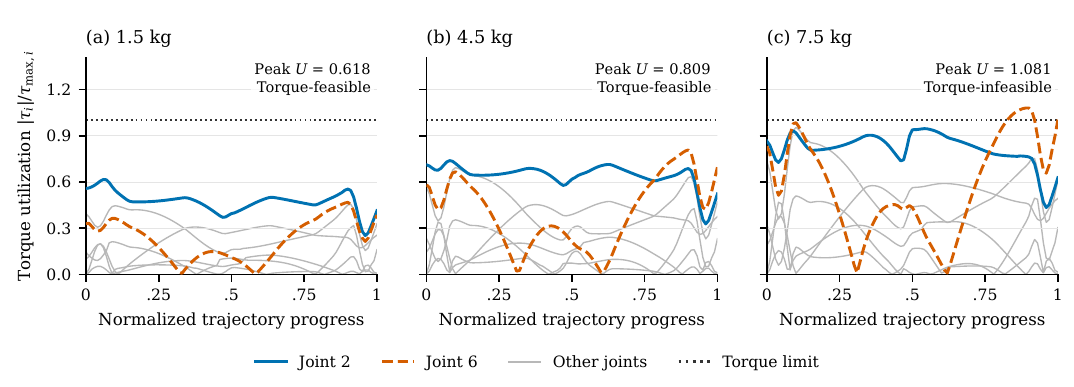}
\caption{Joint torque utilization for one FR3 start--goal pair at
(a) 1.5, (b) 4.5, and (c) 7.5~kg. The task was selected for its
proximity to median peak utilization across the three loads, without
filtering by feasibility. Blue solid and orange dashed lines show
joints~2 and~6, respectively. Gray lines show the remaining joints,
and the dotted line marks the torque limit. Curves show 101 samples
over normalized trajectory progress. Peak values and feasibility
labels use the full-resolution trajectories.}
\label{fig:matched_task_torque}
\end{figure*}

Figure~\ref{fig:matched_task_torque} shows when the limiting joint approaches its torque limit for one representative FR3 start--goal pair. 
We generated a separate trajectory at each payload and evaluated it under that same load.
At 1.5~kg, joint~2 had the highest torque utilization, reaching 0.618. 
Peak utilization rose to 0.809 at 4.5~kg. At 7.5~kg, joint~6 exceeded its limit in the latter part of the motion, reaching 1.081. 
This example illustrates the shift from joint~2 to joint~6 observed across tasks in Fig.~\ref{fig:payload_binding_margin}(a). 
The profiles reflect the combined effects of the generated motion and the applied load.

Across the matched start--goal pairs, median total angular travel decreased for joint~2 and increased for joint~6 between 1.5 and 7.5~kg. 
Over the same payload range, the median paired change in peak joint velocity was approximately $+0.1\%$.
Thus, the two joints changed how far they moved, while peak velocity remained broadly stable across tasks. 

\subsection{Jacobian Conditioning and Torque Margin Distribution}

At configuration $q$, the gravitational wrench of an end-effector payload contributes the following joint torque when the wrench and Jacobian are expressed in compatible coordinates:
\begin{equation}
\label{eq:payload_gravity_mapping}
\tau_{\mathrm{payload,grav}}(q,l)
= J(q)^\top F_{\mathrm{payload,grav}}(l).
\end{equation}
This mapping relates the torque at each joint to the wrench direction and effective moment arm. 
We evaluate the resulting joint torque margins using the full inverse dynamics.

At 7.5~kg, the median peak torque for joint~6 exceeded its limit by 5.9\%, while joint~2 retained a median margin of 12.0\% (Fig.~\ref{fig:payload_binding_margin}b). 
Thus, joint~6 can limit trajectory feasibility even when joint~2 retains substantial torque capacity.

We use CHOMP as a reference because it tied with OMPL for the highest rated payload among the classical planners on FR3. 
Across all five payloads, the FM-PCTG samples had lower median peak utilization and higher 95th-percentile peak utilization than the CHOMP samples. 
At 7.5~kg, only 24.50\% of FM-PCTG trajectories and 22.83\% of CHOMP trajectories satisfied all joint torque limits.

\begin{table*}[t]
\centering
\caption{Torque feasibility and peak torque utilization on FR3 under different payloads.}
\label{tab:franka_torque_comparison}
\begin{tabular*}{\linewidth}{@{\extracolsep{\fill}}llccc@{}}
\hline
Payload (kg) & Method & Feasible (\%) $\uparrow$
& Median $U$ $\downarrow$ & P95 $U$ $\downarrow$ \\
\hline
1.5 & FM-PCTG & 95.47 & 0.601 & 0.986 \\
1.5 & CHOMP   & 98.05 & 0.607 & 0.926 \\
3.0 & FM-PCTG & 88.41 & 0.687 & 1.147 \\
3.0 & CHOMP   & 89.83 & 0.699 & 1.083 \\
4.5 & FM-PCTG & 77.81 & 0.800 & 1.299 \\
4.5 & CHOMP   & 77.72 & 0.819 & 1.242 \\
6.0 & FM-PCTG & 59.49 & 0.946 & 1.424 \\
6.0 & CHOMP   & 56.74 & 0.966 & 1.402 \\
7.5 & FM-PCTG & 24.50 & 1.087 & 1.628 \\
7.5 & CHOMP   & 22.83 & 1.123 & 1.570 \\
\hline
\end{tabular*}
\end{table*}

%% ============================================================
\section{Safety and Operational Envelope}
\label{sec:safety}
%% ============================================================

Deploying FM-PCTG at super-nominal payloads requires explicit management of thermal loading, duty-cycle constraints, and torque exceedance margins that are absent from nominal-payload operating assumptions.

\subsection{Thermal Limits and Duty-Cycle Constraints}

Actuator heat generation is dominated by $I^2R$ resistive losses, with motor current proportional to joint torque, so thermal power scales as$P_{\mathrm{heat}} \propto \tau^2$.
Sustained operation at $3\, \tau_{\mathrm{rated}}$ on the binding joint produces $\sim 9\times$ nominal heat load, overwhelming thermal management within seconds.
FM-PCTG implicitly mitigates this by distributing torque away from the binding joint, but operational-level protections are still required:

\begin{itemize}
\item \textbf{Duty cycle.}
At $l > 2\,l_{\mathrm{nom}}$, limit to $\leq 33\%$ duty cycle (one super-nominal cycle per three nominal cycles).
For FR3 at $l = 6.44\,\text{kg}$ ($2.15\,l_{\mathrm{nom}}$), a rest interval of $\geq 45\,\text{s}$ per cycle is recommended from Franka's thermal derating     curves~\cite{franka3_datasheet}.
\item \textbf{Temperature monitoring.}
Enforce $T_{\mathrm{joint}} < 50\, ^\circ\text{C}$ (FR3 controller API) before executing super-nominal payload trajectories.
\item \textbf{Velocity scaling.}
If thermal limits are approached during operation, time-scaling the trajectory by factor $k>1$ reduces peak joint velocities, lowering the Coriolis term $C(q,\dot{q};l) \dot{q}$ and providing runtime safety margin without regenerating the trajectory.
\end{itemize}

\subsection{Recommended Operating Envelope}

The preceding analysis identifies joint torque as a limiting factor in individual motions. 
For a candidate trajectory at a super-nominal payload, we propose checking the start and goal configurations for at least $10^\circ$ of clearance from each joint limit. 
For payloads above $2\,l_{\mathrm{nom}}$, we also propose capping each joint's speed at 75\% of its rated value. 
The resulting trajectory can then be screened in MuJoCo by requiring $\max_t |\tau_i(t)| \leq \tau_{i,\mathrm{rated}}/1.2$ for every joint~$i$. 
This criterion reserves approximately 17\% of rated torque as a buffer for the simulation-to-hardware discrepancy observed in Section~4.4.

During hardware execution, the controller should monitor joint torques against the protective limits specified for the platform and stop the motion when a limit is reached. 
Repeated operation also requires thermal validation at the intended payload and cycle duration. 
The experiments reported here assess individual trajectories and leave the allowable duty cycle for repeated operation undetermined.

\subsection{Operationalising FM-PCTG in Production}

Three modifications to standard robot control stacks are required:

\textbf{Real-time trajectory serving.}
FM-PCTG operates offline; its 10.63ms inference latency is negligible relative to trajectory execution times of 3--10\,s.
Integration with ROS~2 requires a trajectory action server accepting $(l, x^s, x^g)$ and returning 256-step joint position sequences.

\textbf{Controller payload declaration.}
The robot controller's internal payload parameter must be set to actual $l$
(not $l_{\mathrm{nom}}$) before execution so that gravity compensation and
inertia estimation are correct.
Failure to update this parameter amplifies tracking errors and effective joint
torques, compounding the sim-to-real gap.

\textbf{Trajectory resampling and feedforward.}
The 256-step position sequence must be resampled to the controller's native frequency (typically 1\,kHz) via cubic spline interpolation, with Savitzky--Golay velocity and acceleration feedforward terms supplied to the joint-space impedance law.
%% ============================================================
\section{Discussion}
\label{sec:discussion}
%% ============================================================

Trajectory geometry is an underexplored degree of freedom in robotics---one that can unlock substantial payload capacity from existing hardware without modification.
The proposed FM-PCTG demonstrates that this gap is learnable and exploitable: by modeling payload-feasible trajectories as a conditional manifold and learning the flow matching transport to that manifold, the method discovers geometrically favorable trajectory families characterized by compact postures, coordinated velocity profiles, and balanced joint workload.
The resulting 17.84\% improvement in rated payload on FR3 and 21.0\% on physical hardware represent meaningful capability extensions achievable without hardware upgrade or controller modification beyond updating the payload declaration.

The broader implication extends beyond manipulation: any robotic system whose effective capability depends on motion geometry---force-controlled assembly, cable-suspended manipulation, legged locomotion with carried loads---stands to benefit from trajectory-geometry-aware generative planning.
Flow matching's combination of fast inference, conditional diversity, and monotone manifold approach makes it a well-suited backbone for this class of problems.

Two limitations bound the current work.
First, FM-PCTG generates trajectories offline and does not support real-time replanning in response to execution-time payload disturbances.
Extending to a receding-horizon formulation---integrating the learned velocity field over a moving time window in response to sensor feedback---would bring the framework into the online planning regime.
Second, training data is generated by cuRobo, so the model can only learn trajectory families accessible to that planner.
Incorporating physics-simulator feedback in an iterative refinement loop could push beyond the existing data distribution toward globally optimal high-payload trajectories.

%% ============================================================
\begin{appendices}

\section*{Supplementary Materials}

\subsection*{S1\quad Full Residual Trajectory Derivation}

The cubic Hermite basis functions are the unique degree-3 polynomials on $[0,1]$ satisfying $\phi^s(0)=\phi^g(1)=1$, $\phi^s(1)=\phi^g(0)=0$, with zero first derivatives at both endpoints:
\begin{align}
\phi^s(\lambda) &= 1 - 3\lambda^2 + 2\lambda^3, \\
  \phi^g(\lambda) &= 3\lambda^2 - 2\lambda^3.
\end{align}

The residual window $\phi^r(\lambda) = \lambda(1-\lambda)$ vanishes at both endpoints (guaranteeing exact boundary constraints) while having nonzero first derivatives ($\phi^{r\prime}(0) = 1$, $\phi^{r\prime}(1) = -1$), allowing the residual to encode joint-velocity offsets at the boundary.
The inverse map is $x^r_k = (x_k - x^b_k)/\phi^r(\lambda_k)$ for $k \in \{1,\ldots,K{-}2\}$, and $x^r_0 = x^r_{K-1} = \mathbf{0}$.

\subsection*{S2\quad Savitzky--Golay Velocity and Acceleration Estimation}

Given joint positions in a sliding window of half-width $M$ (total size $2M+1$), a degree-$q$ polynomial $y_k(i) = \sum_{p=0}^q \alpha_{kp}\,i^p$ is fitted by least squares over local coordinates $i \in [-M, M]$.
Velocity and acceleration at the centre point are:
\begin{equation}
\dot{x}_k = \frac{\alpha_{k1}}{\Delta t}, \qquad \ddot{x}_k = \frac{2\alpha_{k2}}{(\Delta t)^2}.
\end{equation}
Default parameters: $M = 5$, $q = 3$, $\Delta t = T_{\mathrm{exec}}/256$.

\subsection*{S3\quad U-Net Architecture Specifications}
The velocity network is a one-dimensional U-Net that operates along the trajectory time axis. Its encoder has four levels with 64, 128, 256, and 512 channels. 
Each level contains two residual blocks, each with two one-dimensional convolutional layers followed by group normalization and GELU activation. Stride-2 downsampling reduces the temporal resolution between encoder levels. 
The bottleneck contains two additional residual blocks with 512 channels. The decoder restores temporal resolution through upsampling and receives skip connections from the corresponding encoder levels.

The payload encoder maps the 64-dimensional Gaussian basis representation of payload mass to a 512-dimensional conditioning vector through two hidden layers of 256 units each. 
Feature-wise linear modulation (FiLM) applies this conditioning vector after group normalization in each residual block. 
The complete model contains $15.26$ million parameters.

\subsection*{S4\quad Sensitivity of AUPCC to $l_{\max}$}

\begin{table}[t]
\centering
\caption{AUPCC for
  $l_{\max} \in \{2, 3, 4,5\}\times l_{\mathrm{nom}}$ on each
  UR5e}
\label{tab:sensitivity test ur5e}
\begin{tabular*}{\linewidth}{@{\extracolsep{\fill}} c c c c @{}}
\toprule
$l_{\max}$ (kg) & FM-PCTG & CuRobo & CHOMP \\
\midrule
10 & 0.987 & 0.948 & 0.947 \\
15 & 0.915 & 0.800 & 0.880 \\
20.0 & 0.774 & 0.637 & 0.744\\
25.0 & 0.635 & 0.472 &0.613\\
\bottomrule
\end{tabular*}
\end{table}

\begin{table}[t]
\centering
\caption{AUPCC for
  $l_{\max} \in \{2, 2.5, 3,3.5\}\times l_{\mathrm{nom}}$ on each
  DEX}
\label{tab:sensitivity test Richtech-v3}
\begin{tabular*}{\linewidth}{@{\extracolsep{\fill}} c c c c @{}}
\toprule
$l_{\max}$ (kg) & FM-PCTG & CuRobo & CHOMP \\
\midrule
10.0 & 0.782 & 0.762 & 0.566 \\
12.5 & 0.626 & 0.610 & 0.453 \\
15.0 & 0.526 & 0.507 & 0.377\\
17.5 & 0.447 & 0.436 & 0.324\\
\bottomrule
\end{tabular*}
\end{table}

\begin{table}[t]
\centering
\caption{AUPCC for
  $l_{\max} \in \{2, 2.5, 3,3.5\}\times l_{\mathrm{nom}}$ on each
  Frank3}
\label{tab:sensitivity test Frank3}
\begin{tabular*}{\linewidth}{@{\extracolsep{\fill}} c c c c @{}}
\toprule
$l_{\max}$ (kg) & FM-PCTG & CuRobo & CHOMP \\
\midrule
6 & 0.984 & 0.621 & 0.905 \\
7.5 & 0.942 & 0.517 & 0.802 \\
9 & 0.758 & 0.433 & 0.678\\
10.5 & 0.721 & 0.373 &0.595\\
\bottomrule
\end{tabular*}
\end{table}

Tables~\ref{tab:sensitivity test ur5e}, \ref{tab:sensitivity test Richtech-v3}, and \ref{tab:sensitivity test Frank3} report the sensitivity of AUPCC to $l_{\text{max}}$. 
On UR5e, FM-PCTG maintains the highest AUPCC across the tested values of $l_{\max}$, although the relative ordering of CuRobo and CHOMP changes. 
Its relative gain over CuRobo increases with $l_{\max}$, while its gain over CHOMP varies. 
The overall AUPCC spread is smallest at the lowest tested upper bound, closest to the rated payload. 
Given UR5e’s relatively high joint torque limits, we extend the tested range to $l_{\max}=5l_{\mathrm{nom}}$. 
These results indicate that the upper-bound choice affects the performance gaps while preserving FM-PCTG’s leading position among the tested methods.

\end{appendices}

\bibliography{sn-bibliography}

\end{document}